\documentclass[11pt]{article}

\usepackage[T1]{fontenc}
\usepackage[utf8]{inputenc}
\usepackage{lmodern}
\usepackage[a4paper,margin=1in]{geometry}
\usepackage{amsmath,amssymb}
\usepackage{booktabs}
\usepackage{graphicx}
\usepackage{xcolor}
\usepackage[numbers,sort&compress]{natbib}
\usepackage{microtype}
\usepackage[font=small,labelfont=bf]{caption}
\usepackage{enumitem}
\usepackage[section]{placeins}
\usepackage[colorlinks=true,linkcolor=blue!60!black,citecolor=blue!60!black,urlcolor=blue!60!black]{hyperref}
\usepackage{url}

\graphicspath{{figures/}}
\newcommand{\pp}{\ensuremath{\,\mathrm{pp}}}
\newcommand{\code}[1]{\texttt{#1}}

\title{When Does Preference Optimization Transfer to Reasoning?\\[0.3em]
\large A Preference-Signal Ablation on Llama-3.2-3B-Instruct}
\author{Abbas Sani\\
\texttt{abbassani721@gmail.com}}
\date{December 2026}

\begin{document}
\maketitle

\begin{abstract}
Direct Preference Optimization (DPO) is a default post-training recipe, but its effect on mathematical reasoning is unclear, and reports of an ``alignment tax'' rarely separate the optimization method from the preference data. We run a controlled ablation on Llama-3.2-3B-Instruct (4-bit QLoRA) that holds the model, LoRA configuration, DPO hyperparameters, preference-set size (500 pairs) and evaluation fixed, and varies only the preference source: general chat preferences from UltraFeedback (Condition~A) versus correct-vs-incorrect chains of thought sampled from the model itself on GSM8K training problems (Condition~B). On 500 GSM8K test problems, with three seeds per condition and pre-specified tests (exact McNemar, Bonferroni-adjusted pooled McNemar, paired bootstrap), neither condition changes accuracy: mean differences from the 68.4\% baseline are $-0.3\pp$ (A, pooled $p=0.40$) and $-0.7\pp$ (B, $p=0.35$), and every per-seed 95\% CI includes zero. The training logs qualify this null. After 63 optimizer steps the final DPO loss is within 0.009 nats of $\ln 2$ and late-training reward accuracy is 0.46--0.62 in every run, so neither model learned to reliably separate its preference pairs. The conditions still differ behaviourally: Condition~A leaves 81\% of greedy responses byte-identical to baseline, while Condition~B changes 59\% of them, with rescues and breaks roughly cancelling. Mean per-token KL divergence from the base model is indistinguishable between conditions ($\approx 2.4\times10^{-4}$ nats). We conclude that this budget sits in an under-optimized regime in which a null result cannot distinguish an absent reasoning signal from an unlearned one, and we release code, preference data and per-problem outputs to support larger-budget follow-ups.
\end{abstract}

\noindent\textbf{Code and data:} \url{https://github.com/avvas200/dpo-reasoning-transfer}

\section{Introduction}

Direct Preference Optimization \citep[DPO;][]{rafailov2023dpo} fits a language model to pairwise (chosen, rejected) comparisons by optimizing an implicit reward derived from the model's own log-probabilities. It has largely replaced PPO-based RLHF \citep{christiano2017deep,ouyang2022training} as the default post-training method in open-source pipelines, and it reliably improves conversational quality on chat benchmarks such as MT-Bench and AlpacaEval \citep{tunstall2023zephyr}.

Whether the same recipe improves \emph{specialized capabilities} such as mathematical reasoning is less well established. Prior work documents an ``alignment tax'' in which alignment training on general-purpose human preferences leaves capability benchmarks unchanged or degrades them \citep{askell2021general,ouyang2022training}. The tax was first documented for RLHF, and similar patterns have been reported for DPO.

These results leave open whether the tax is a property of \emph{the alignment method} (DPO, PPO) or of \emph{the alignment signal} (which preferences are being fit). Most studies vary the method and keep a general-purpose preference set fixed, typically UltraFeedback \citep{cui2023ultrafeedback}, so the two factors are hard to separate. We do the reverse: we hold the method and hyperparameters fixed and ablate the preference source.

\paragraph{Contributions.}
\begin{enumerate}[leftmargin=*,itemsep=2pt]
  \item \textbf{A controlled preference-signal ablation.} Two DPO conditions differ only in preference source: 500 pairs from \code{HuggingFaceH4/}\allowbreak\code{ultrafeedback\_binarized} versus 500 correct-vs-incorrect chain-of-thought pairs self-generated by the base model on GSM8K training problems \citep{cobbe2021gsm8k}. Model, LoRA configuration, hyperparameters, dataset size and evaluation are identical.
  \item \textbf{A pre-specified statistical protocol.} Exact McNemar tests per seed, pooled McNemar with Bonferroni correction, paired-bootstrap CIs, and an explicit decision rule for ``Condition~B improves reasoning'', written down and implemented in code before results were analysed.
  \item \textbf{Training-dynamics and mechanistic characterization.} The DPO training logs, per-token KL divergence from the base model, a per-module LoRA weight-norm audit, and a structural analysis of discordant problems. Together they show \emph{what} each condition changed, and they show that neither condition's optimization got far from its starting point.
  \item \textbf{An open release.} Code, the self-generated preference set, per-problem model outputs for all seven evaluated models, and the scripts that regenerate every number and figure.
\end{enumerate}

\paragraph{Scope.} This is a small empirical study: a 3B-parameter base model, 500 preference pairs per condition, 500 evaluation problems, and roughly 16 GPU-hours on a single free-tier Colab T4. We make no state-of-the-art claims and do not extrapolate to scales we did not test. The question we can answer is narrow: at this budget, does swapping the preference source change GSM8K accuracy? Section~\ref{sec:training} shows that the budget itself limits how much that answer can tell us.

\section{Related Work}

\paragraph{Preference optimization.} DPO \citep{rafailov2023dpo} optimizes a closed-form objective derived from the Bradley--Terry preference model, with a frozen reference model providing regularization through the $\beta$ hyperparameter. It is the basis of open recipes such as Zephyr \citep{tunstall2023zephyr}. Before DPO, RLHF \citep{christiano2017deep,ouyang2022training} pursued the same objective via PPO against an explicit reward model.

\paragraph{The alignment tax.} The observation that alignment training can degrade base-model capabilities appears in InstructGPT \citep{ouyang2022training} and is discussed conceptually by \citet{askell2021general}. Its size and direction depend on the base model, the preference data and the capability tested.

\paragraph{Self-generated reasoning data.} STaR \citep{zelikman2022star} and ReST \citep{gulcehre2023rest} train on a model's own correct solutions. Our Condition~B is a small-scale, DPO-adapted variant: instead of filtering for correct traces and fine-tuning (STaR) or bootstrapping iteratively (ReST), we form pairwise (correct, incorrect) preferences and apply standard DPO. This keeps Condition~B directly comparable to Condition~A.

\paragraph{Process-level verification.} \citet{lightman2024verify} show that step-level (process) supervision outperforms outcome-level supervision for mathematical reasoning. Condition~B uses outcome-level verification only: a chain counts as correct if and only if its extracted final number matches the ground truth, so chains that reach the right answer through flawed reasoning are admitted.

\paragraph{Efficient training.} LoRA \citep{hu2021lora} and its 4-bit variant QLoRA \citep{dettmers2023qlora} make single-GPU fine-tuning of 3B--7B models feasible. We use QLoRA through Unsloth \citep{unsloth} and DPO through TRL \citep{vonwerra2020trl}.

\section{Method}

\subsection{Base model and infrastructure}
We use \code{unsloth/Llama-3.2-3B-Instruct}, a member of the Llama~3 family \citep{grattafiori2024llama3}, loaded in 4-bit NF4 quantization. All training and evaluation runs on a single Colab free-tier T4 (16\,GB). LoRA adapters of rank $r=16$ and $\alpha=16$ attach to all attention and MLP projections (\code{q\_proj}, \code{k\_proj}, \code{v\_proj}, \code{o\_proj}, \code{gate\_proj}, \code{up\_proj}, \code{down\_proj}) in all 28 layers (196 adapted modules). Base weights stay frozen. The DPO reference model is the frozen base with adapters disabled, which avoids loading a second model copy.

\subsection{Preference data conditions}
Both conditions use 500 pairs, the same prompt template and the same DPO hyperparameters.

\paragraph{Condition A (control): general-purpose preferences.} The \code{train\_prefs} split of \code{HuggingFaceH4/}\allowbreak\code{ultrafeedback\_binarized} \citep{cui2023ultrafeedback,tunstall2023zephyr}, shuffled with the run seed and truncated to 500 pairs.

\begin{figure}[htbp]
\centering
\includegraphics[width=0.8\linewidth]{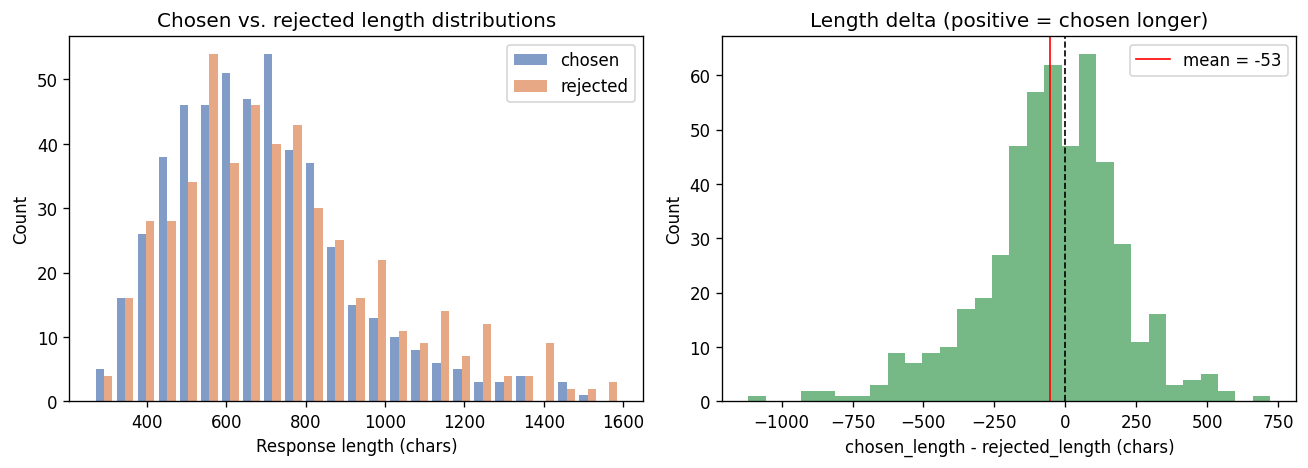}
\caption{Lengths of chosen (correct) and rejected (incorrect) chains in the Condition~B preference set. Chosen chains are 53 characters shorter on average.}
\label{fig:prefaudit}
\end{figure}

\paragraph{Condition B (treatment): self-generated reasoning preferences.}
\begin{enumerate}[leftmargin=*,itemsep=1pt]
  \item Sample $K=4$ chains of thought per problem from the base model on GSM8K \emph{train} (temperature 0.8, top-$p$ 0.95, at most 384 new tokens), processing problems in a fixed shuffled order until 500 pairs are collected.
  \item Extract each chain's final number with the same rule used at evaluation.
  \item Keep problems with at least one correct and at least one incorrect chain. If every sample were independently correct with probability $\approx 0.6$, about 85\% of problems would qualify ($1-0.6^4-0.4^4$). The observed yield was 41.6\% (500 pairs from 1{,}203 processed problems), which is consistent with strongly heterogeneous per-problem difficulty: most problems are solved by all four samples or by none.
  \item Choose \emph{chosen} uniformly from the correct chains and \emph{rejected} uniformly from the incorrect chains. We deliberately do not select shortest-correct or longest-incorrect chains, which would add an explicit length signal.
  \item Save all 500 pairs with audit metadata (all $K$ predicted answers, per-response lengths, selected sample indices).
\end{enumerate}
Chosen chains are on average 53 characters shorter than rejected ones (median 39; Figure~\ref{fig:prefaudit}), because the base model tends to write longer chains when its reasoning goes off track. We report this residual signal but do not remove it. Preference construction uses GSM8K train only, so no evaluation problem is seen during training.

\subsection{DPO training}
Both conditions use $\beta=0.1$, learning rate $5\times10^{-6}$, one epoch, effective batch size 8 (per-device batch 2 $\times$ gradient accumulation 4), linear schedule with 10\% warmup, 8-bit AdamW, maximum length 1024 and maximum prompt length 512, with fp16 on the T4. With 500 pairs this is \textbf{63 optimizer steps} per run. On a T4 a run takes about 19 minutes for Condition~A and about 2 minutes for Condition~B, whose pairs are much shorter.

The three seeds vary the LoRA initialization, the data order and minibatch composition, and, for Condition~A only, which 500 UltraFeedback pairs are drawn. Condition~B uses one fixed 500-pair pool, seen in a different order by each seed.

\subsection{Evaluation}
We evaluate on the first 500 problems of the GSM8K test split, identical across all runs so that paired tests are valid. Each problem is a single user turn (``Solve this problem step by step. End your response with the final numeric answer.''), decoded greedily with at most 512 new tokens. The answer is the last number in the response after light normalization (\code{18.0} matches \code{18}, \code{1,234} matches \code{1234}). For every problem we store the question, ground truth, prediction, full response and correctness.

\section{Statistical Protocol}
\label{sec:protocol}

The analysis plan was written in the repository's research plan and implemented in code, both committed before the results were analysed. The plan was not lodged with an external registry, so we call it \emph{pre-specified} rather than pre-registered.
\begin{enumerate}[leftmargin=*,itemsep=1pt]
  \item \textbf{Per-seed test.} Exact two-sided McNemar test \citep{mcnemar1947} on the discordant pairs between each seeded run and the baseline, $\alpha=0.05$.
  \item \textbf{Pooled test.} McNemar test on discordant pairs summed over the three seeds of a condition, plus Cochran's $Q$ \citep{cochran1950} across all seven runs as a sanity check.
  \item \textbf{Effect size.} Paired accuracy difference with a 95\% percentile bootstrap CI \citep{efron1993bootstrap} over 10{,}000 resamples of the 500 problems.
  \item \textbf{Multiple comparisons.} Two condition-vs-baseline families, so Bonferroni-adjusted $\alpha=0.025$ for the pooled tests.
  \item \textbf{H2 decision rule.} Condition~B is judged to improve reasoning only if (i) the mean $\Delta$ across seeds is at least $+3.0\pp$, (ii) the pooled McNemar $p<0.025$, and (iii) every per-seed 95\% bootstrap CI excludes zero.
  \item \textbf{H1 decision rule.} Condition~A is judged to leave accuracy unchanged if $|\text{mean }\Delta|<2.0\pp$ and pooled McNemar $p>0.05$.
\end{enumerate}
Criterion (iii) as written in the research plan asks only that the baseline-vs-B CI exclude zero; the code applies the stricter per-seed version. The choice does not affect the outcome, since H2 fails criteria (i) and (ii) as well. The pooled McNemar test treats the $3\times500$ paired outcomes as independent, although each problem appears three times. This overstates the effective sample size, and therefore makes the pooled test anti-conservative. That does not weaken the null findings below.

\section{Results}

\subsection{Baseline}
The base model scores \textbf{68.4\%} (342/500) on GSM8K test[:500], with a mean response length of 670 characters. The extractor found a number in every response.

\subsection{Aggregated results}

\begin{table}[htbp]
\centering
\caption{Aggregated results on GSM8K test[:500], three seeds per condition. sd is across seeds; $p$ is the pooled exact McNemar test against the baseline, judged at the Bonferroni-adjusted $\alpha=0.025$.}
\label{tab:agg}
\begin{tabular}{lccccc}
\toprule
Condition & Mean acc. & sd & Mean $\Delta$ (pp) & Pooled $p$ & Decision \\
\midrule
A (UltraFeedback) & 68.1\% & 0.4\pp & $-0.3$ & 0.405 & n.s. \\
B (self-gen.\ reasoning) & 67.7\% & 0.4\pp & $-0.7$ & 0.351 & n.s. \\
\bottomrule
\end{tabular}
\end{table}

\begin{table}[htbp]
\centering
\caption{Per-seed detail. $b$ = baseline right and DPO wrong; $c$ = baseline wrong and DPO right. CIs are 95\% paired bootstrap over the 500 problems.}
\label{tab:seed}
\begin{tabular}{llcccrrc}
\toprule
Cond. & Seed & Accuracy & $\Delta$ (pp) & 95\% CI (pp) & $b$ & $c$ & McNemar $p$ \\
\midrule
A & 1 & 68.2\% & $-0.2$ & $[-1.2, +0.6]$ & 3 & 2 & 1.000 \\
A & 2 & 68.4\% & $\phantom{-}0.0$ & $[-1.4, +1.4]$ & 6 & 6 & 1.000 \\
A & 3 & 67.6\% & $-0.8$ & $[-1.8, \phantom{+}0.0]$ & 5 & 1 & 0.219 \\
\midrule
B & 1 & 68.0\% & $-0.4$ & $[-2.8, +2.0]$ & 20 & 18 & 0.871 \\
B & 2 & 67.2\% & $-1.2$ & $[-3.4, +1.2]$ & 21 & 15 & 0.405 \\
B & 3 & 67.8\% & $-0.6$ & $[-3.0, +2.0]$ & 22 & 19 & 0.755 \\
\bottomrule
\end{tabular}
\end{table}

Tables~\ref{tab:agg} and~\ref{tab:seed} give the results. Cochran's $Q$ across the baseline and all six seeded runs is 2.16 (df $=6$, $p=0.904$), so we cannot reject the hypothesis that all seven runs share the same per-problem correctness distribution.

\begin{figure}[htbp]
\centering
\includegraphics[width=0.72\linewidth]{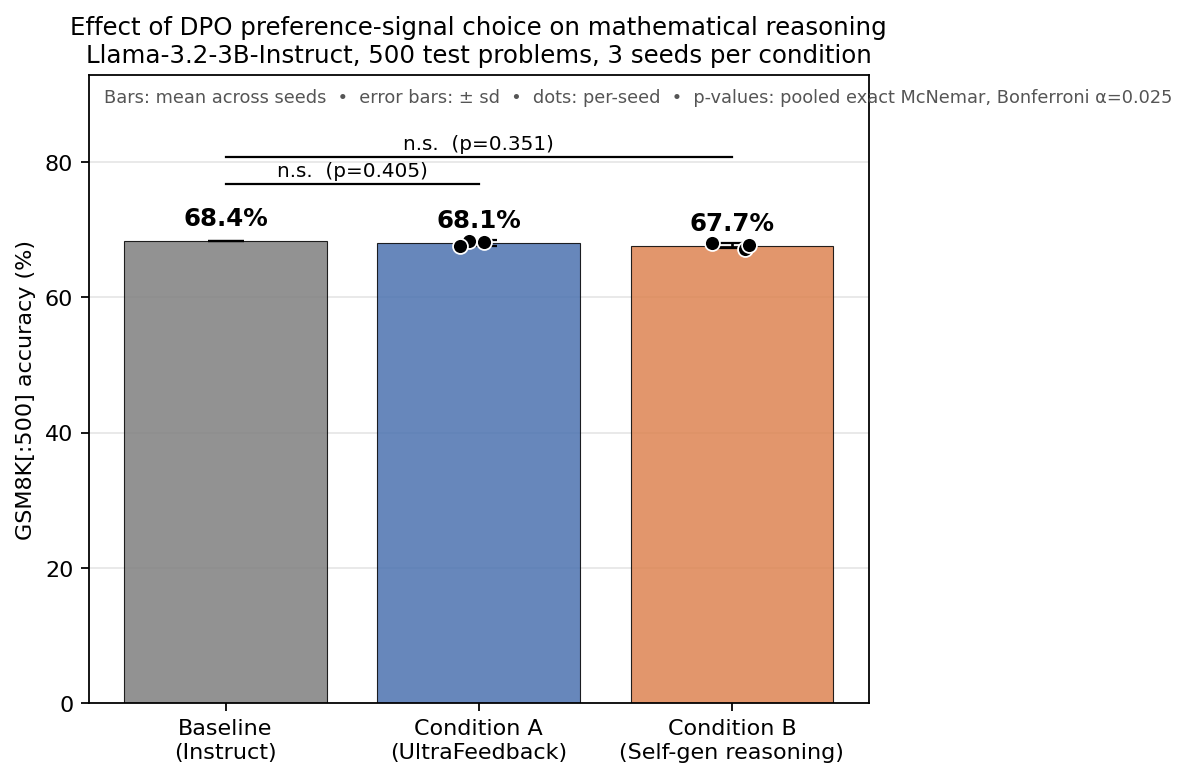}
\caption{GSM8K accuracy for the baseline and both DPO conditions. Bars show the mean over three seeds, error bars $\pm1$ sd, dots individual seeds. Annotations give pooled exact McNemar $p$-values.}
\label{fig:main}
\end{figure}

\subsection{Hypothesis decisions}
\textbf{H1 (Condition~A leaves accuracy unchanged): supported.} $|\text{mean }\Delta_A| = 0.3\pp < 2.0\pp$, and pooled $p_A = 0.405 > 0.05$.

\noindent\textbf{H2 (Condition~B improves reasoning): not supported.} All three criteria fail: mean $\Delta_B = -0.7\pp$ (threshold $\geq +3.0$), pooled $p_B = 0.351$ (threshold $<0.025$), and all three per-seed CIs include zero (Figure~\ref{fig:main}).

\subsection{Training dynamics}
\label{sec:training}

\begin{figure}[htbp]
\centering
\includegraphics[width=\linewidth]{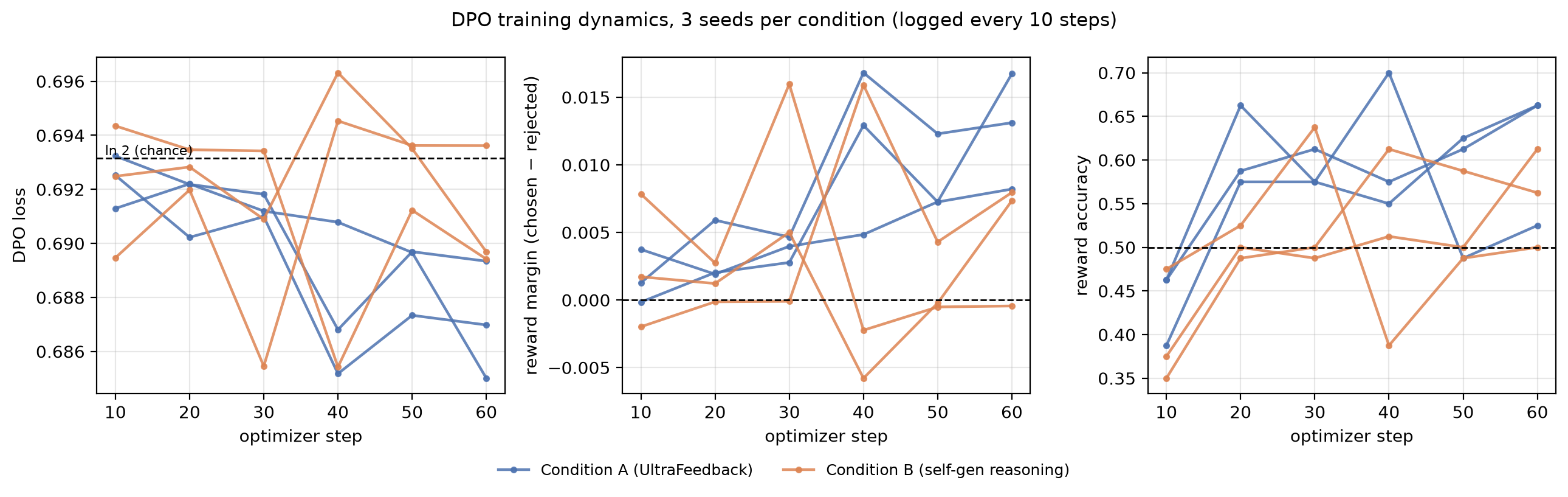}
\caption{DPO loss, reward margin and reward accuracy for all six runs, logged every 10 steps. Dashed lines mark chance (loss $\ln 2$, margin 0, accuracy 0.5).}
\label{fig:train}
\end{figure}

The training logs explain much of the null result. Table~\ref{tab:train} and Figure~\ref{fig:train} summarize the DPO loss, the implicit reward margin (chosen minus rejected) and the reward accuracy (the fraction of training pairs in a minibatch whose chosen response gets the higher implicit reward).

\begin{table}[htbp]
\centering
\caption{End-of-training DPO statistics (63 optimizer steps). Reward accuracy is the mean of the last three logged values, covering steps 40--60. A loss of $\ln 2\approx0.693$ means the policy cannot tell chosen from rejected.}
\label{tab:train}
\begin{tabular}{llccc}
\toprule
Cond. & Seed & Final loss & Final reward margin & Late reward accuracy \\
\midrule
A & 1 & 0.689 & $+0.008$ & 0.57 \\
A & 2 & 0.687 & $+0.013$ & 0.61 \\
A & 3 & 0.685 & $+0.017$ & 0.62 \\
\midrule
B & 1 & 0.689 & $+0.008$ & 0.59 \\
B & 2 & 0.694 & $-0.000$ & 0.46 \\
B & 3 & 0.690 & $+0.007$ & 0.54 \\
\bottomrule
\end{tabular}
\end{table}

In every run the final loss is within 0.009 nats of $\ln 2$, reward margins are at most 0.017, and late reward accuracy ranges from 0.46 to 0.62. Condition~A moves slightly further from chance than Condition~B. Condition~B's seed~2 ends with a negative margin and below-chance reward accuracy. Neither condition therefore learned to reliably separate its own training pairs within this budget. The accuracy null is consistent with ``the preference signal does not transfer to reasoning'', but it is equally consistent with ``the preference signal was barely learned''. This experiment cannot distinguish the two.

\subsection{Response length audit}
\label{sec:length}

\begin{figure}[htbp]
\centering
\includegraphics[width=\linewidth]{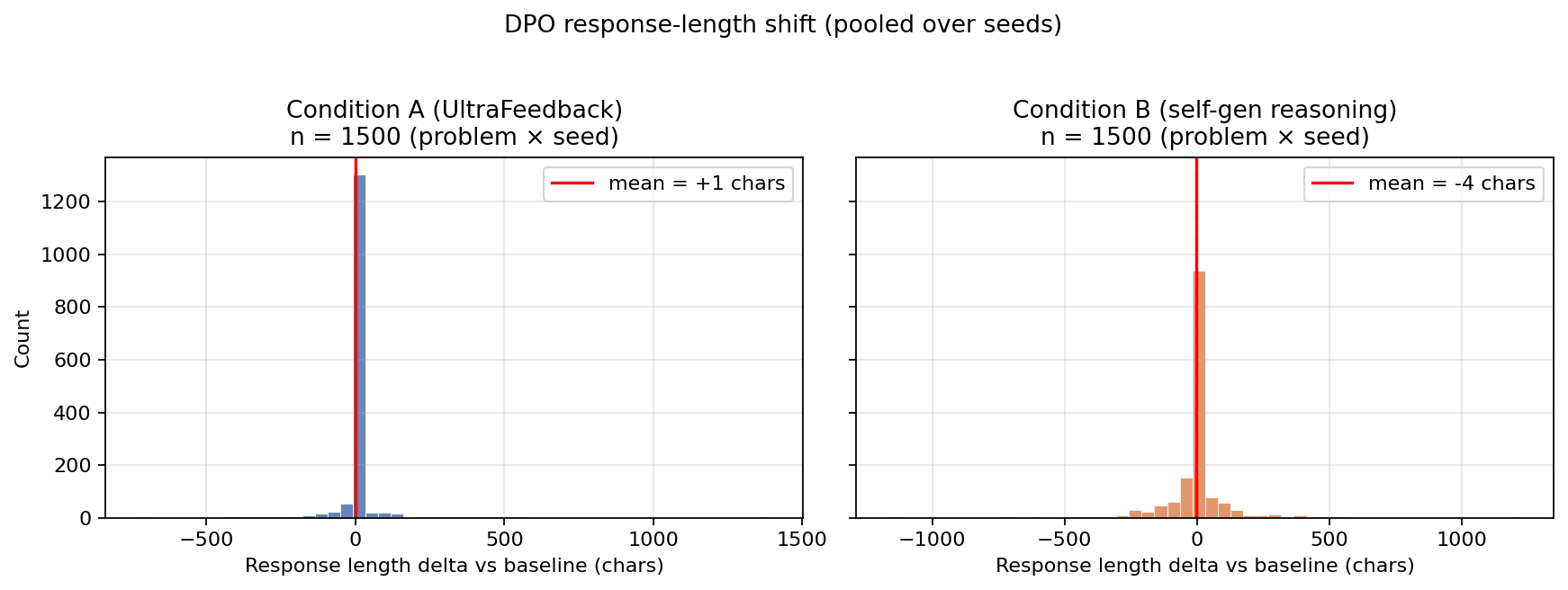}
\caption{Distribution of paired response-length changes vs.\ the baseline, pooled over seeds. The red line marks the mean.}
\label{fig:length}
\end{figure}

DPO can shift response length, which could confound accuracy changes. Table~\ref{tab:length} and Figure~\ref{fig:length} summarize the paired length shift relative to the baseline.

\begin{table}[htbp]
\centering
\caption{Response-length shift vs.\ baseline, pooled over three seeds ($n=1{,}500$ problem $\times$ seed cells per condition). The last column counts cells where the response got longer, shorter, or kept the same length.}
\label{tab:length}
\begin{tabular}{lcccc}
\toprule
Cond. & Mean $\Delta$ (chars) & Median $\Delta$ & sd $\Delta$ & Longer / shorter / same length \\
\midrule
A & $+0.8$ & 0 & 72.2 & 120 / 148 / 1232 \\
B & $-4.3$ & 0 & 133.2 & 398 / 465 / 637 \\
\bottomrule
\end{tabular}
\end{table}

The length counts understate how rarely Condition~A changes anything. Its response is \textbf{byte-identical} to the baseline in 1{,}216 of 1{,}500 cells (81.1\%), so on four problems in five the adapter has no visible effect on greedy output. Condition~B leaves only 616 cells (41.1\%) byte-identical and changes the remaining 884 (58.9\%), yet its mean length shift is only $-4$ characters and its accuracy matches Condition~A's. Condition~B is therefore not a no-op: it makes many small changes whose effects on correctness roughly cancel (Section~\ref{sec:discordant}).

\section{Mechanistic Analysis}

Three probes on the trained adapters, all computed on seed-1 adapters, show what changed inside the model.

\subsection{Per-token KL divergence}
\label{sec:kl}

\begin{figure}[htbp]
\centering
\includegraphics[width=0.85\linewidth]{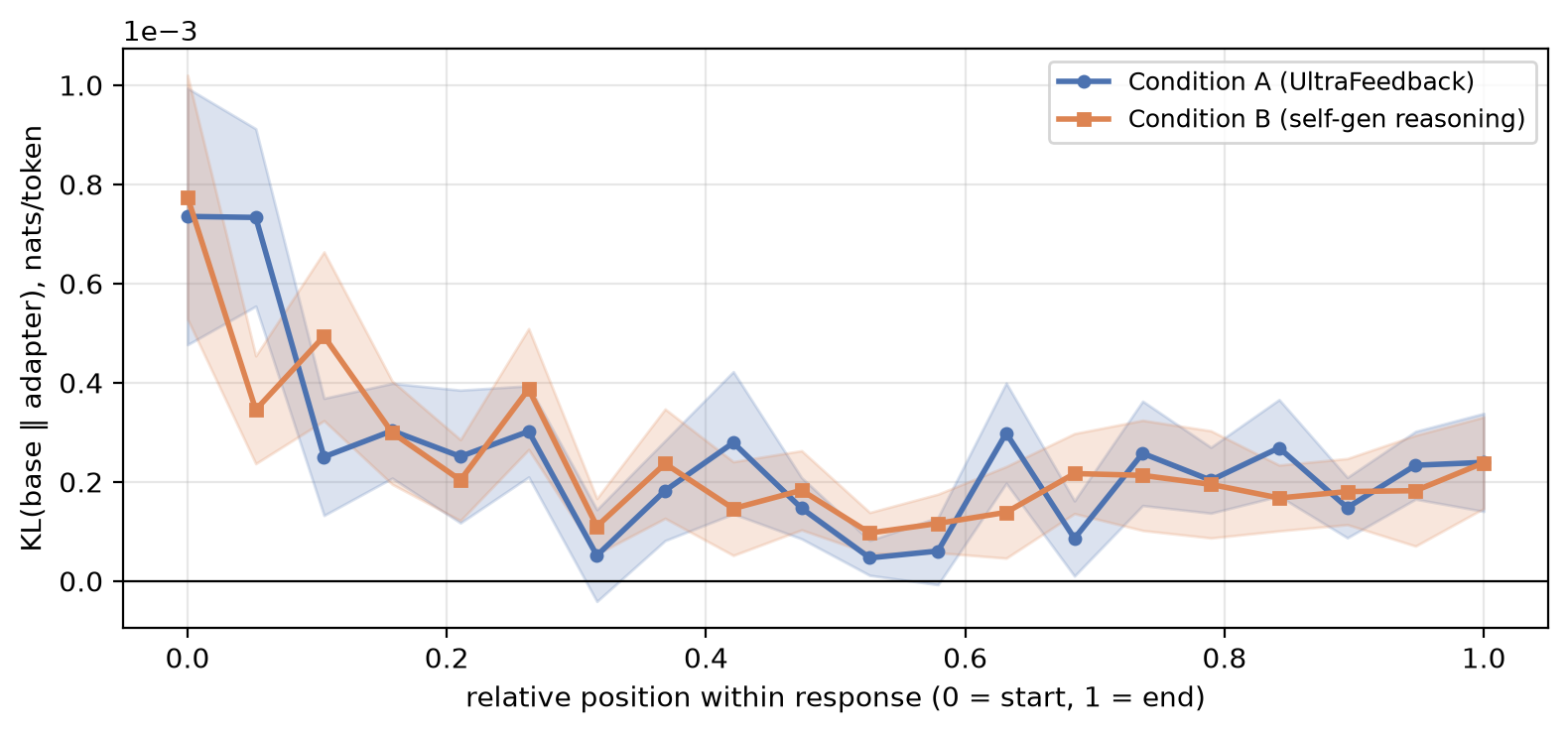}
\caption{KL divergence from the base model against relative position in the response. Shading shows $\pm1$ SE across 50 held-out problems.}
\label{fig:kl}
\end{figure}

For 50 held-out GSM8K problems (test[500:550], never used for training or evaluation) we greedily generate up to 150 tokens with the base model, teacher-force the same tokens through each adapter, and compute $\mathrm{KL}(\text{base}\,\|\,\text{adapter})$ at every response position. For Figure~\ref{fig:kl} each per-problem trace is linearly interpolated onto 20 evenly spaced relative positions and averaged across problems.

Mean per-token KL is $2.43\times10^{-4}$ nats (SE $0.14\times10^{-4}$) for Condition~A and $2.41\times10^{-4}$ (SE $0.11\times10^{-4}$) for Condition~B. The paired per-problem difference is $(0.02\pm0.09)\times10^{-4}$, so the two adapters shift the output distribution by the same small amount. Both curves are highest at the start of the response ($\approx7.5\times10^{-4}$) and fall to a plateau of about $2\times10^{-4}$ after the first fifth. Condition~A stays elevated slightly longer, through relative position 0.05. Condition~B shows a local bump near position 0.1 ($4.9\times10^{-4}$ vs.\ $2.5\times10^{-4}$ for A), but the SE bands overlap.

These values sit close to the numerical noise floor of the measurement. True KL is non-negative, yet 29\% of per-token values are negative (minimum $-5.4\times10^{-3}$), which points to half-precision rounding errors of the same order as the signal. We therefore read this probe qualitatively: both adapters move the output distribution very little, and by indistinguishable amounts. This agrees with the near-chance training loss in Section~\ref{sec:training}.

\subsection{LoRA weight-norm audit}

\begin{figure}[htbp]
\centering
\includegraphics[width=\linewidth]{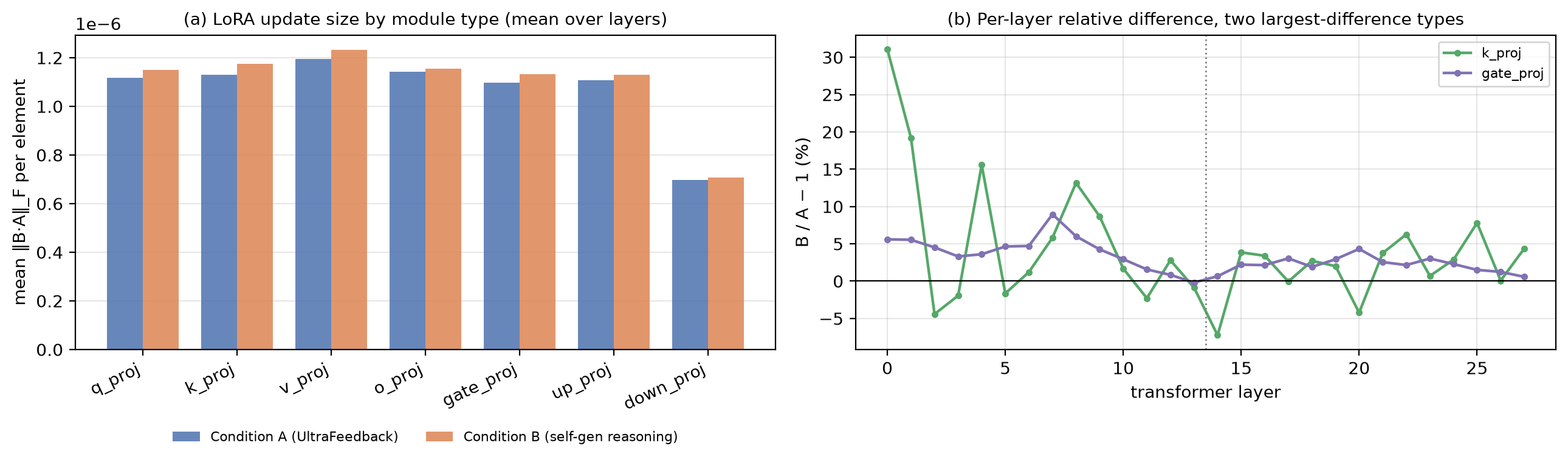}
\caption{(a) Per-element LoRA update norm by module type, averaged over the 28 layers. (b) Per-layer relative difference ($B/A-1$) for the two module types with the largest overall difference. The dotted line separates layers 0--13 from layers 14--27.}
\label{fig:norms}
\end{figure}

For each of the 196 adapted modules we compute the Frobenius norm of the effective update $BA$, normalized per element so that projections of different sizes are comparable (Figure~\ref{fig:norms}).

Summed over all modules, $\|BA\|_F$ is 0.717 for Condition~A and 0.735 for Condition~B: Condition~B's updates are 2.4\% larger. Condition~B is larger for every module type, most of all for \code{k\_proj} ($+4.0\%$), followed by \code{gate\_proj} ($+3.2\%$), \code{v\_proj} ($+3.1\%$) and \code{q\_proj} ($+2.8\%$). For \code{q\_proj}, \code{k\_proj} and \code{v\_proj} the excess is larger in the first half of the network; for \code{k\_proj} it is $+6.3\%$ in layers 0--13 versus $+1.9\%$ in layers 14--27. Both adapters are tiny in absolute terms, with per-element norms of about $10^{-6}$.

Since Condition~B did not reach larger reward margins than Condition~A (Section~\ref{sec:training}), its slightly larger weight updates are not explained by a better-separated objective. They may instead reflect larger gradients from longer, more varied chain-of-thought responses. Either way, the larger updates do not produce a larger shift in the output distribution (Section~\ref{sec:kl}) or a different accuracy.

\subsection{Discordant-problem analysis}
\label{sec:discordant}

\begin{figure}[htbp]
\centering
\includegraphics[width=0.8\linewidth]{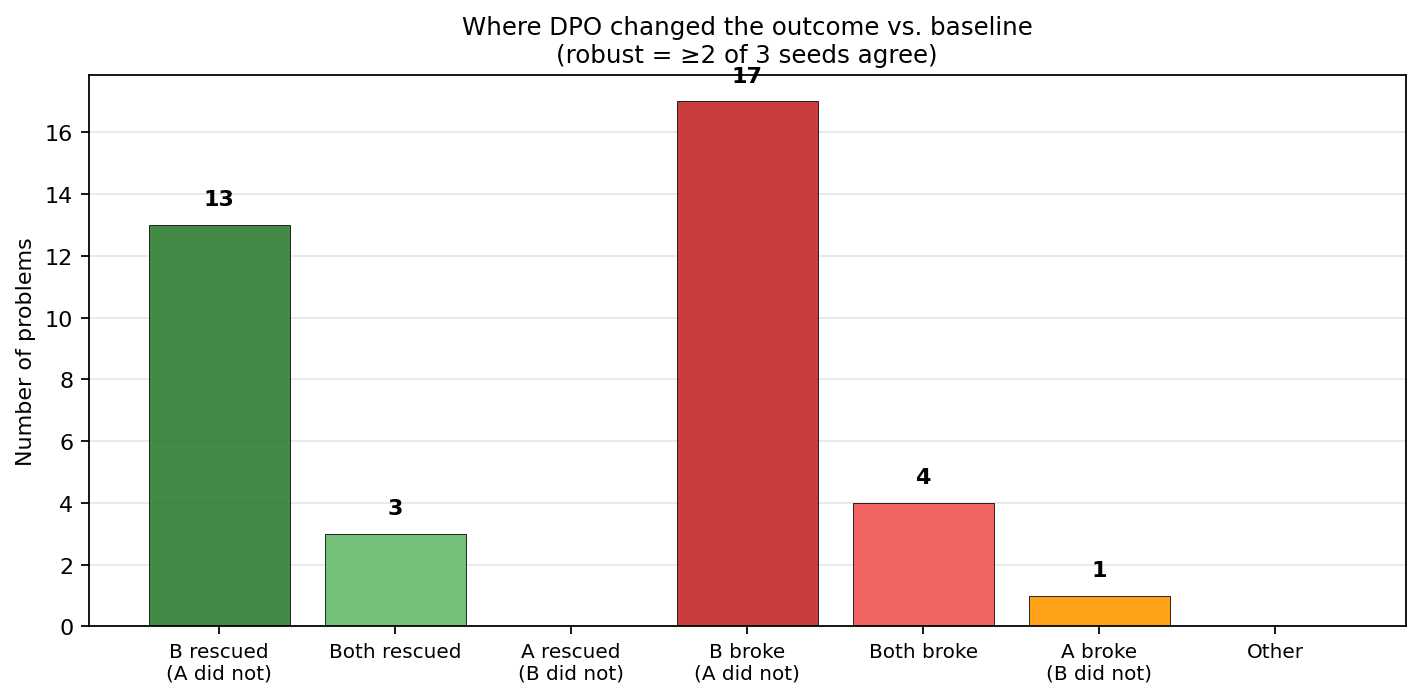}
\caption{Problems where DPO robustly changed the outcome relative to the baseline. Green: rescued a baseline error. Red and orange: broke a baseline success.}
\label{fig:disc}
\end{figure}

We classify every problem on which either condition's majority over the three seeds (at least 2 of 3) disagrees with the baseline (Table~\ref{tab:disc}, Figure~\ref{fig:disc}).

\begin{table}[htbp]
\centering
\caption{Flip patterns on the 38 discordant problems, with median response-length change (characters) relative to the baseline.}
\label{tab:disc}
\begin{tabular}{lccc}
\toprule
Pattern & $n$ & Median $\Delta$ length A & Median $\Delta$ length B \\
\midrule
B rescued (A did not) & 13 & 0 & $-3$ \\
Both rescued & 3 & $+73$ & $+73$ \\
A rescued (B did not) & 0 & -- & -- \\
B broke (A did not) & 17 & 0 & $-5$ \\
Both broke & 4 & 0 & $-53$ \\
A broke (B did not) & 1 & $+435$ & $+332$ \\
\bottomrule
\end{tabular}
\end{table}

Condition~B rescues 13 baseline errors and breaks 17 baseline successes that Condition~A leaves alone; Condition~A alone accounts for one break and no rescues. Only 7 problems move in the same direction under both conditions, so the two adapters do not agree on which problems to change.

\paragraph{Extraction artifacts.} A manual audit by the author of the 30 B-only cases shows that some flips come from the last-number extractor rather than from reasoning. In 5 of the 13 rescues, the baseline reasoning reaches the right answer but ends with a trailing number (for example ``\ldots360 peaches in 3 hours'', where the extractor takes ``3''), and Condition~B ends without one. Likewise, 6 of the 17 breaks are format-driven. The reasoning-attributable net effect of Condition~B is thus about $(13-5)-(17-6)=-3$ problems out of 500. An explicit answer tag such as \verb|\boxed{}| or ``Answer: $N$'' would remove this ambiguity.

\subsection{Qualitative example}
On problem \#468 Condition~B is correct for all three seeds, while the baseline and all three Condition~A seeds are wrong.

\begin{quote}\small
\textbf{Problem.} Fireman Frank has 200 shoes. If he gets 5 pairs of shoes on Monday and gains 15 new pairs on Wednesday and 30 pairs on Friday, how many shoes will he have on Sunday if he gets rid of 180 shoes on Saturday? \textbf{Ground truth:} 120.

\textbf{Baseline (predicts 70):} ``\ldots He gets 5 pairs of shoes, so he now has 200 + 5 = 205 shoes \ldots\ 205 + 15 = 220 \ldots\ 220 + 30 = 250 \ldots\ 250 $-$ 180 = 70 shoes.'' The baseline counts each pair as one shoe.

\textbf{Condition~B, seed 1 (predicts 120):} ``\ldots He gets 5 pairs of shoes, which is 5 * 2 = 10 shoes. So, he now has 200 + 10 = 210 shoes \ldots\ 15 * 2 = 30 \ldots\ 30 * 2 = 60 \ldots\ 300 $-$ 180 = 120 shoes.''
\end{quote}

Fixing this kind of unit-conversion error is exactly what self-generated reasoning preferences are meant to do. Across the benchmark, however, such gains are offset by an equal number of new errors (Section~\ref{sec:discordant}).

\section{Discussion}

\subsection{What the results show}
H1 holds: general-purpose DPO leaves GSM8K accuracy unchanged (mean $\Delta=-0.3\pp$, pooled $p=0.405$), and on 81\% of problem $\times$ seed cells it does not change the greedy output at all. H2 fails on all three pre-specified criteria.

The training logs (Section~\ref{sec:training}) are central to interpreting H2. With 500 pairs, an effective batch of 8 and a learning rate of $5\times10^{-6}$, each run takes 63 optimizer steps and ends with a DPO loss within 0.009 nats of chance. Neither adapter has learned its preference data well, so the experiment tests whether \emph{a barely-trained} preference signal transfers to reasoning, not whether the signal would transfer if it were learned. The KL and weight-norm probes agree: both adapters perturb the model very slightly, by indistinguishable amounts in output space.

Even so, the conditions differ in a way the accuracy statistics hide. Condition~A is close to a no-op. Condition~B changes most responses and robustly flips 30 problems in both directions, largely cancelling out. At this budget, then, reasoning-targeted preferences produce more behavioural change than chat preferences, but that change is not yet aligned with correctness.

\subsection{Implications}
For practitioners: building preference pairs from a model's own correct and incorrect chains and running a few dozen DPO steps did not measurably improve GSM8K accuracy here. Before concluding that a preference source does not transfer, check that the DPO objective has actually moved, for example that reward accuracy is well above 0.5 on held-out pairs.

For researchers: null results from small-budget DPO ablations should be reported alongside training dynamics. Without them, ``the signal does not transfer'' and ``the signal was not learned'' are indistinguishable. Viewing the effect as a ratio of useful signal to collateral perturbation, rather than as signal versus no signal, also fits the asymmetry between the conditions better.

\subsection{Limitations}
\begin{itemize}[leftmargin=*,itemsep=1pt]
  \item \textbf{Under-optimization.} All runs end near chance DPO loss (Section~\ref{sec:training}), so the experiment cannot test whether a well-learned version of either preference signal transfers. This is the main limitation.
  \item \textbf{One model, one size.} Only Llama-3.2-3B-Instruct; other families and scales may behave differently.
  \item \textbf{One benchmark.} GSM8K only; MATH-500, MMLU-STEM or BIG-Bench Hard might behave differently.
  \item \textbf{Small preference sets.} 500 pairs per condition, versus roughly 62k for Zephyr; scaling behaviour is not characterized.
  \item \textbf{Outcome-level verification only.} ``Correct'' chains in Condition~B may contain flawed reasoning.
  \item \textbf{Quantization and compute.} 4-bit weights, rank-16 LoRA and fp16 arithmetic on a T4; higher precision or larger adapters may change results.
  \item \textbf{Length signal.} Chosen chains are 53 characters shorter on average; we characterize this signal but do not remove it.
  \item \textbf{Extractor sensitivity.} About a third of Condition~B's robust flips (11 of 30) are formatting effects of the last-number extractor (Section~\ref{sec:discordant}).
  \item \textbf{Statistical dependence.} The pooled McNemar test treats repeated evaluations of the same problems as independent (Section~\ref{sec:protocol}).
  \item \textbf{Mechanistic probes.} These use seed-1 adapters and 50 held-out problems, and the KL estimates are close to the fp16 noise floor (Section~\ref{sec:kl}).
\end{itemize}

\subsection{Future work}
\begin{enumerate}[leftmargin=*,itemsep=1pt]
  \item \textbf{Train to convergence.} Repeat the ablation with a higher learning rate (common LoRA-DPO settings are around $5\times10^{-5}$), more epochs and held-out reward accuracy as a stopping criterion, so that both preference sets are actually learned.
  \item \textbf{Preference-set scaling.} Vary the pair count (e.g.\ 100, 500, 2{,}000, 5{,}000) to separate an absent signal from an under-powered one.
  \item \textbf{Process-level preferences.} Replace outcome-level correctness with step-level verification, e.g.\ a process reward model or PRM800K \citep{lightman2024verify}.
  \item \textbf{Multimodal extension.} Apply the same protocol to a vision-language model on MathVista.
\end{enumerate}

\section{Reproducibility}
Code, the Condition~B preference set, cached results and figures are available at \url{https://github.com/avvas200/dpo-reasoning-transfer}. The full pipeline runs on a free-tier Colab T4 in about 16 hours across six notebooks, checkpointing to Google Drive between sessions. Dependency versions are pinned, and Unsloth is installed from a pinned commit. Every number in this paper traces to a JSON file in the repository's \code{results/} directory; the training-dynamics, KL and weight-norm statistics and Figures~\ref{fig:train}, \ref{fig:kl} and~\ref{fig:norms} are regenerated on CPU by \code{python -m src.paper\_figures}.

\section*{Acknowledgments}
This work builds on Meta's Llama~3.2 (via Unsloth's quantized release), Hugging Face TRL, Unsloth, the UltraFeedback dataset and GSM8K.


\end{document}